\documentclass{article}

\PassOptionsToPackage{numbers, sort}{natbib}

\usepackage[preprint]{neurips_2026}

\usepackage[utf8]{inputenc} 
\usepackage[T1]{fontenc}    
\usepackage{hyperref}       
\usepackage{url}            
\usepackage{booktabs}       
\usepackage{amsfonts}       
\usepackage{nicefrac}       
\usepackage{microtype}      
\usepackage{xcolor}         
\usepackage{amsmath}
\usepackage{graphicx}
\usepackage{algorithm}
\usepackage{algpseudocode}

\hypersetup{
  pdftitle={Predicting What Matters: Calibrated Action Risk for Accepting Latent Forecasts in Dynamic Robot Manipulation},
  pdfsubject={Robot learning},
  pdfkeywords={Vision-language-action models; latent world models; calibration; dynamic manipulation}
}

\title{Predicting What Matters: Calibrated Action Risk for Accepting Latent Forecasts in Dynamic Robot Manipulation}

\author{%
  Rafael Miguel Andrade Costa$^{1}$ \quad
  Isidora Paz Valenzuela Mella$^{2}$ \quad
  Arnav Prithvi Chatterjee$^{3}$ \\
  \textbf{Beatriz Leonor Figueiredo Matos$^{4}$ \quad
  Jason Scott$^{5}$ \quad
  Lukas Matthias Reinhardt$^{6}$} \\
  \textbf{Mariana Isabel Cifuentes Robledo$^{7}$} \\[0.6em]
  \small $^{1}$Department of Informatics, University of \'Evora, \'Evora, Portugal \\
  \small $^{2}$Institute of Engineering Sciences, Universidad de O'Higgins, Rancagua, Chile \\
  \small $^{3}$3D Vision and Robotics AI, Inbolt, Paris, France \\
  \small $^{4}$VISTA Research Group, University of \'Evora, \'Evora, Portugal \\
  \small $^{5}$Independent Researcher \\
  \small $^{6}$Perception and Autonomous Manipulation, Pickle Robot, Cambridge, MA, USA \\
  \small $^{7}$Robotics and Intelligent Systems Research, Universidad de O'Higgins, Rancagua, Chile \\[0.4em]
  \small \texttt{\{rafael.costa, beatriz.matos\}@uevora.pt},
  \texttt{\{isidora.valenzuela, mariana.cifuentes\}@uoh.cl} \\
  \small \texttt{arnav.chatterjee@inbolt.com},
  \texttt{lukas.reinhardt@picklerobot.com},
  \texttt{jasonscott261281@gmail.com}
}

\begin{document}

\nocite{*}

\maketitle

\begin{abstract}
A robot that grasps a moving object must act on where the object will be
when the gripper arrives, not where the camera last saw it.
A recent latent world model for vision-language-action (VLA) policies
forecasts the visual tokens that a frozen policy consumes and stops
forecasting further ahead when the variance across sampled forecasts
crosses a threshold.
This variance weights every token equally, whereas the policy's action
depends on some tokens far more than on others, so a low-variance forecast
can still change the action.
We propose action-risk halting, which keeps the forecast model and the
policy unchanged and replaces only the rule that accepts a forecast.
To estimate whether a forecast will change the action, we train a
lightweight risk head in simulation and calibrate it on held-out episodes.
From statistics available at inference, the risk head predicts whether the
policy's action on a forecast would differ from its action on the true
future observation by more than a tolerance.
A horizon selector extends the forecast until this calibrated risk exceeds
a threshold and falls back to the current observation if it accepts no
horizon.
We evaluate action-risk halting with an OpenVLA policy in
12 simulated dynamic manipulation settings and compare it
with seven baselines, including matched variance halting and
direct sampled action disagreement.
In our experiments, latent variance ranks action error weakly (Spearman
correlation 0.31), and the risk head raises the area under
the receiver operating characteristic curve for detecting high-error
forecasts from 0.71 to 0.79 relative to
calibrated variance.
At the same horizon cap and deadline, action-risk halting raises macro
task success by 6.8 percentage points over matched variance
halting (paired 95\% confidence interval [3.2, 10.4]), with
a 0.6-point drop in success on static scenes.
The results suggest that accepting forecasts by their
predicted effect on the action, rather than by latent uncertainty, aids
dynamic manipulation with a frozen policy.
\end{abstract}

\section{Introduction}
\label{sec:intro}

\begin{figure}[t]
  \centering
  \includegraphics[width=\linewidth]{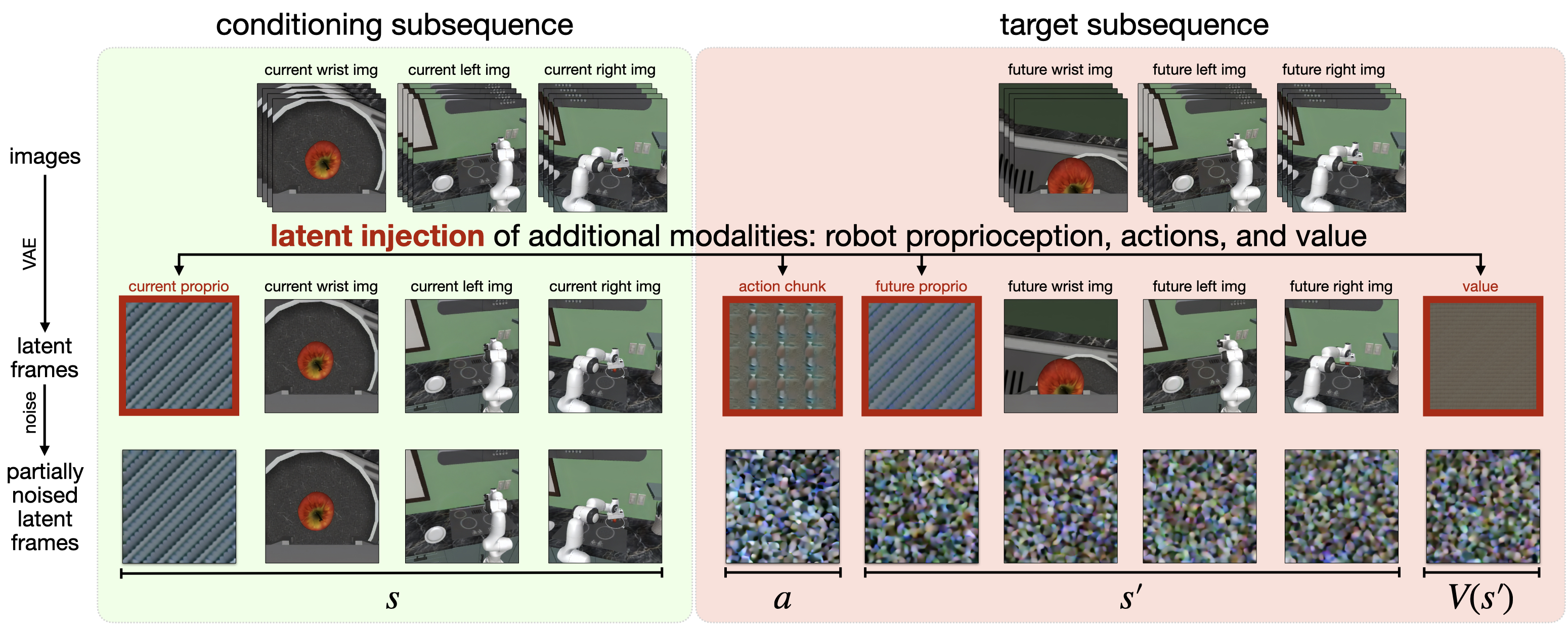}
  \caption{Two forecasts from a held-out conveyor episode have
  similar latent variance, but the policy's action on the first forecast
  matches its action on the true future observation, whereas its action on
  the second forecast misses the grasp (a). Variance halting accepts both
  forecasts, and action-risk halting rejects the second (b).}
  \label{fig:teaser}
\end{figure}

A robot that grasps an object on a moving conveyor must act on where the
object will be when the gripper arrives, not where the camera last saw it.
Vision-language-action (VLA) models map camera images and a language
instruction to robot actions and perform many manipulation tasks after
pretraining on large robot
datasets~\cite{brohan2023rt2,kim2024openvla,black2024pi0}.
These policies act on the current observation, and the time the robot
spends on inference and execution lets a moving object drift away from
where the policy saw it~\cite{black2025rtc}.

To act on the future instead, a robot can predict future observations and
condition its policy on the prediction.
Video-prediction policies generate future frames and derive actions from
them~\cite{du2023unipi,wu2024gr1}.
Anticipatory Horizon Extrapolation with Adaptive Dynamics
(AHEAD)~\cite{syed2026ahead} instead forecasts in the feature space of a
frozen OpenVLA policy~\cite{kim2024openvla}.
AHEAD predicts the visual tokens that the policy would see a few control
steps ahead, splices them into the current token grid, and lets the
unchanged policy act on the result.
Because forecast errors accumulate as the rollout extends, AHEAD draws several forecast
samples at each step and stops rolling forward when the variance across
the samples crosses a threshold.

This variance measures how much the forecast model disagrees with itself,
not how much the disagreement matters to the policy.
It weights every forecast token equally, whereas the action can depend on
a few tokens near the gripper and the target far more than on the rest.
A forecast can therefore have low variance and still change the action
(Figure~\ref{fig:teaser}a), or have high variance in tokens that the policy
ignores and stop the rollout early.
The mismatch resembles the objective mismatch in model-based reinforcement
learning, where a more accurate dynamics model need not yield a better
controller~\cite{lambert2020objective}.
AHEAD already trains its feature alignment layer to reduce the policy's
action error, but its rule for accepting a forecast still relies on latent
variance alone.

We propose \emph{action-risk halting}, which keeps the forecast model, the
alignment layer, and the policy of AHEAD unchanged and replaces only the
rule that accepts a forecast.
To judge a forecast by its effect on the action, we define a bad forecast
as one on which the policy's action differs from its action on the true
future observation by more than a tolerance.
In simulation, we obtain this label for every training forecast by running
the frozen policy on both the forecast and the true future tokens.
A lightweight risk head then learns to predict the label from statistics
available at inference, such as per-token variance, token displacement,
motion magnitude, and horizon, and never sees the true future.
To make its output usable as a probability, we calibrate the risk head
with temperature scaling~\cite{guo2017calibration} on held-out episodes
and choose the acceptance threshold that bounds the error rate among
accepted forecasts, as in selective
classification~\cite{geifman2017selective}.
At inference, a horizon selector extends the forecast until the calibrated
risk exceeds this threshold, uses the accepted horizon closest to the
measured control latency, and falls back to the current observation if it
accepts no horizon.
The risk head adds no policy forward pass at inference beyond the one that
decodes the final action.

We evaluate action-risk halting in simulation with the OpenVLA policy of
AHEAD in 12 dynamic manipulation settings from
four task families (conveyor pickup, moving receptacle,
rolling-object pickup, and accelerating target), plus three
stress settings with abrupt motion changes.
We compare it with seven baselines over 1,200
paired episodes.
The baselines include AHEAD with its published rule, matched variance
halting (the variance rule of AHEAD inside the horizon selector of
action-risk halting), calibrated variance, and direct disagreement among
sampled policy actions.
In our experiments, latent variance ranks action error weakly (Spearman
correlation 0.31), and the risk head raises the area under
the receiver operating characteristic curve (AUROC) for detecting bad
forecasts from 0.71 to 0.79 relative to
calibrated variance.
At matched coverage, action-risk halting lowers the bad-forecast rate by
31\% relative to matched variance halting.
At the same horizon cap and deadline, it raises macro task success by
6.8 percentage points over matched variance halting (paired
95\% confidence interval [3.2, 10.4]), with a
0.6-point drop in success on static scenes.

This paper makes three contributions.
\begin{enumerate}
  \item An empirical characterization of when the latent sample variance
        of a token-space forecast fails to rank the action error of a
        frozen VLA policy, stratified by motion regime and forecast
        horizon.
  \item Action-risk halting, a calibrated risk head and horizon selector
        that replace only the forecast acceptance rule of AHEAD and add no
        policy forward pass at inference.
  \item A paired closed-loop comparison of forecast acceptance rules under
        a matched forecast model, policy, horizon cap, and deadline, which
        includes calibrated variance and direct sampled action
        disagreement.
\end{enumerate}

\section{Related Work}
\label{sec:related}

Action-risk halting draws on six lines of work, namely VLA policies and the
latency of acting on moving objects, predictive world models for robot
control, uncertainty and rollout horizons in model-based control,
decision-aware models, calibration and failure prediction, and the uneven
use of visual tokens by VLA policies.
Table~\ref{tab:related} compares action-risk halting with the prior
methods that decide how far ahead to trust a learned forecast.

\begin{table}[t]
  \centering
  \caption{Methods that decide how far ahead to trust a learned forecast,
  compared by the quantity they forecast, the signal that sets the horizon
  or accepts a forecast, and the consumer of the forecast.}
  \label{tab:related}
  \small
  \begin{tabular}{@{}p{0.2\linewidth}p{0.2\linewidth}p{0.31\linewidth}p{0.21\linewidth}@{}}
    \toprule
    Method & Forecast quantity & Horizon or acceptance signal
      & Consumer of the forecast \\
    \midrule
    MVE~\cite{feinberg2018mve}
      & environment state & fixed depth
      & value targets in training \\
    MBPO~\cite{janner2019mbpo}
      & environment state & short branched rollouts
      & policy training data \\
    PETS~\cite{chua2018pets}
      & environment state & fixed planning horizon, ensemble sampling
      & planner \\
    STEVE~\cite{buckman2018steve}
      & state, reward, value & ensemble variance of value targets
      & value targets in training \\
    AHEAD~\cite{syed2026ahead}
      & tokens of a frozen VLA & threshold on forecast sample variance
      & frozen policy at inference \\
    Action-risk halting
      & tokens of a frozen VLA & calibrated predicted action error
      & frozen policy at inference \\
    \bottomrule
  \end{tabular}
\end{table}

\subsection{VLA Policies and Acting on Moving Objects}
\label{sec:related:vla}

Vision-language-action (VLA) models map camera images and a language
instruction to robot actions.
RT-1~\cite{brohan2022rt1} trained a transformer policy on large real-world
robot datasets, and RT-2~\cite{brohan2023rt2} co-fine-tuned a pretrained
vision-language model to output actions as tokens.
Octo~\cite{ghosh2024octo} and OpenVLA~\cite{kim2024openvla} released open
generalist policies, and OpenVLA-OFT~\cite{kim2025oft} studied fine-tuning
choices that raise the success and speed of OpenVLA.
OpenVLA builds on the Prismatic vision-language
models~\cite{karamcheti2024prismatic}, whose vision encoder combines
DINOv2~\cite{oquab2024dinov2} and SigLIP~\cite{zhai2023siglip} features of
image patches in the manner of the Vision
Transformer~\cite{dosovitskiy2021vit}, so the policy perceives a scene as a
grid of patch tokens.
$\pi_0$~\cite{black2024pi0} generates continuous actions with flow
matching, $\pi_{0.5}$~\cite{black2025pi05} extends this line toward
open-world generalization, and SmolVLA~\cite{shukor2025smolvla}
reduces the cost of training and inference with a small model and an
asynchronous inference stack.
CogACT~\cite{li2024cogact} attaches a diffusion action module to a
vision-language model, RDT-1B~\cite{liu2025rdt} scales a diffusion
foundation model for bimanual manipulation, and
FAST~\cite{pertsch2025fast} compresses action sequences into tokens for
autoregressive VLA training.
These policies condition on the current observation, so the time between
image capture and action execution matters when objects move.
Action chunking reduces how often a policy runs.
ACT~\cite{zhao2023act} predicts sequences of actions with a transformer,
and Diffusion Policy~\cite{chi2023diffusion} represents a visuomotor policy
as a conditional denoising diffusion process over action sequences.
Chunks executed open loop can react slowly to change, and Bidirectional
Decoding~\cite{liu2025bid} samples candidate chunks at test time and
selects among them by backward coherence and forward contrast.
Real-time chunking~\cite{black2025rtc} targets the inference delay of
chunked flow policies so that execution continues while the policy
computes the next chunk.
In reinforcement learning, concurrent control~\cite{xiao2020thinking}
selects actions while the previous action still executes, and delay-aware
model-based control~\cite{chen2021delay} folds a known action delay into
the learned dynamics.
Outside learned generalist policies, closed-loop grasp synthesis such as
GG-CNN~\cite{morrison2018ggcnn} replans grasps in real time as the scene
changes, TossingBot~\cite{zeng2019tossingbot} learns to throw objects by
combining a physics model with a learned residual, and dynamic grasping
systems predict the motion of a target explicitly and plan reachable
grasps on it, as in the reachability- and motion-aware framework of
\citet{akinola2021dynamic}.
These methods change the policy, its decoding, or its execution schedule,
whereas action-risk halting leaves the policy and its execution unchanged
and decides only which predicted observation the policy receives.

\subsection{Predictive World Models for Robot Control}
\label{sec:related:worldmodels}

World models learn to predict how observations evolve and let an agent act
on the predictions.
\citet{ha2018worldmodels} trained a compact policy inside a learned
generative model of the environment, and PlaNet~\cite{hafner2019planet}
learned latent dynamics from images and planned online in the latent space.
Dreamer~\cite{hafner2020dreamer} learned behaviors by backpropagating
through imagined latent trajectories, DreamerV2~\cite{hafner2021dreamerv2}
extended this to discrete latent states,
DreamerV3~\cite{hafner2023dreamerv3} trained policies from imagined latent
rollouts across more than 150 tasks with one configuration, and
DayDreamer~\cite{wu2022daydreamer} applied the approach to physical robots.
IRIS~\cite{micheli2023iris} uses a transformer over discrete image tokens
as a sample-efficient world model, and
TD-MPC2~\cite{hansen2024tdmpc2} scaled latent model-predictive control
across 104 continuous-control tasks.
Joint-embedding predictive architectures predict in representation space
rather than pixel space, first for images~\cite{assran2023ijepa} and then
for video in V-JEPA~2~\cite{assran2025vjepa2}, which also plans robot
actions zero-shot.
DINO-WM~\cite{zhou2024dinowm} predicts future patch features of a
pretrained DINOv2 encoder instead of pixels and plans with these features
zero-shot.
Generative simulators such as Genie~\cite{bruce2024genie},
UniSim~\cite{yang2024unisim}, and iVideoGPT~\cite{wu2024ivideogpt} learn
interactive video models that respond to actions.
In robot manipulation, action-conditioned video
prediction~\cite{finn2016unsupervised} learned how actions change camera
images, Visual Foresight~\cite{ebert2018visualforesight} planned with such
models by imagining the visual outcomes of candidate actions, and video
prediction has since become a route to policy learning.
UniPi~\cite{du2023unipi} generates a video plan from text and recovers
actions from it with an inverse dynamics model, and
GR-1~\cite{wu2024gr1} and GR-2~\cite{cheang2024gr2} pretrain on video
generation and then predict future frames and actions jointly.
Seer~\cite{tian2024seer} conditions an inverse dynamics model on forecast
visual states, the Video Prediction Policy~\cite{hu2025vpp} conditions
actions on predicted representations inside a video diffusion model, and
FLARE~\cite{zheng2025flare} aligns policy features with latent embeddings of
future observations.
These methods train the policy, or part of it, together with the
prediction, so the policy learns how much to rely on the forecast.
AHEAD~\cite{syed2026ahead} instead keeps a 7B OpenVLA policy frozen.
It forecasts the saliency-selected patch tokens of the policy's own vision
encoder with conditional flow matching~\cite{lipman2023flow,liu2023rectified},
a relative of diffusion models~\cite{ho2020ddpm}, conditions the forecast on motion
estimated from optical flow, and rolls forward for an adaptive horizon that
ends when the variance across forecast samples crosses a threshold.
A feature alignment layer maps the forecast tokens back to the input
distribution of the policy.
Because the frozen policy cannot learn to discount a poor forecast, the
rule that accepts a forecast carries more weight in AHEAD than in methods
that train the policy jointly.
Action-risk halting keeps every component of AHEAD and replaces only this
acceptance rule.

\subsection{Uncertainty and Rollout Horizon in Model-Based Control}
\label{sec:related:horizon}

Model-based control has long used the uncertainty of a learned model to
decide how far to trust it.
Deep ensembles~\cite{lakshminarayanan2017ensembles} and Monte Carlo
dropout~\cite{gal2016dropout} estimate predictive uncertainty from the
spread of several predictions, and \citet{kendall2017uncertainties}
separate aleatoric from epistemic uncertainty in vision models.
PETS~\cite{chua2018pets} propagates uncertainty through an ensemble of
probabilistic dynamics models during planning, and
ME-TRPO~\cite{kurutach2018metrpo} regularizes policy learning with a model
ensemble.
Ensemble disagreement also drives exploration in
Plan2Explore~\cite{sekar2020plan2explore}, keeps offline model-based
reinforcement learning pessimistic where the model is uncertain in
MOPO~\cite{yu2020mopo} and MOReL~\cite{kidambi2020morel}, and slows a
mobile robot in unfamiliar situations in uncertainty-aware collision
avoidance~\cite{kahn2017uncertainty}.
Several methods limit the horizon over which they use a model.
MVE~\cite{feinberg2018mve} expands value targets with model rollouts to a
fixed depth, and MBPO~\cite{janner2019mbpo} uses short model rollouts
branched from real states and motivates this choice with an analysis of
compounding model error.
STEVE~\cite{buckman2018steve} interpolates between value targets of
different rollout lengths and weights each length by the inverse of its
ensemble variance, so the model contributes only where it introduces
little error.
STEVE is the closest prior rule to action-risk halting, because it ties
the horizon to the uncertainty of a downstream quantity rather than of the
state.
Action-risk halting differs in three respects.
It acts at inference for a frozen policy rather than in the value targets
of reinforcement learning, it predicts the error of the policy's action
rather than measuring the spread of an ensemble, and it calibrates this
prediction to a bounded error rate among accepted forecasts.
AHEAD's variance rule belongs to the family of spread-based signals, and
the experiments in this paper measure how well such a signal ranks the
action error of a frozen policy.

\subsection{Decision-Aware Models and Evaluation}
\label{sec:related:decision}

A model that predicts the world accurately on average need not support
good decisions.
\citet{lambert2020objective} identified this objective mismatch in
model-based reinforcement learning, where the likelihood of a dynamics
model correlates poorly with the return of the resulting controller.
The value-aware loss of \citet{farahmand2017vaml} trains a model to
preserve the value function rather than the state, and the value
equivalence principle of \citet{grimm2020value} calls two models
equivalent when they yield the same Bellman updates.
MuZero~\cite{schrittwieser2020muzero} learns a model that predicts only
reward, policy, and value and plans with it at superhuman level in board
games and Atari.
Goal-aware prediction~\cite{nair2020goal} models only the parts of the
scene that matter for reaching a goal.
In autonomous driving, \citet{philion2020planner} evaluate a 3D detector by
the change it causes in a planner's output rather than by detection
accuracy alone.
AHEAD applies the same idea in training, where its feature alignment layer
reduces the frozen policy's action error.
Action-risk halting applies it at a different point, namely to the
decision about whether to use a forecast at all, and it does so without
changing what the forecast model learns.
The planner-centric metric of \citet{philion2020planner} is the closest
evaluation analogue, since both measure an upstream prediction by its
effect on a downstream decision.

\subsection{Calibration, Selective Prediction, and Failure Prediction}
\label{sec:related:calibration}

A risk estimate is useful for acceptance only if its probabilities match
observed error rates.
\citet{guo2017calibration} showed that modern neural networks are often
miscalibrated and that temperature scaling corrects much of the
miscalibration on held-out data, and \citet{minderer2021revisiting}
revisited this finding for more recent architectures.
Isotonic regression~\cite{zadrozny2002transforming} offers a
nonparametric alternative, \citet{kuleshov2018calibrated} extend
recalibration to regression, and \citet{ovadia2019trust} show that
uncertainty estimates degrade under dataset shift.
Selective classification~\cite{geifman2017selective} rejects inputs whose
confidence falls below a threshold chosen to bound the risk among accepted
inputs, and SelectiveNet~\cite{geifman2019selectivenet} learns the
prediction and the reject option jointly.
The maximum softmax probability~\cite{hendrycks2017baseline} gives a simple
baseline for detecting misclassified inputs, and
ConfidNet~\cite{corbiere2019confidnet} learns to predict the probability of
the true class as a better confidence target.
Conformal prediction~\cite{angelopoulos2021gentle} offers distribution-free
coverage guarantees under exchangeability, and
KnowNo~\cite{ren2023knowno} uses it to let a language-model planner ask for
help when it is uncertain.
\citet{lindemann2023conformal} use conformal prediction to bound the error
of trajectory predictions for agents in dynamic environments and plan
safely around them.
In robotics, introspective perception~\cite{daftry2016introspective}
learns to predict failures of a vision system from its inputs.
For learned manipulation policies, Sentinel~\cite{agia2024sentinel}
monitors the temporal consistency of a generative policy's actions and the
progress of the task, FAIL-Detect~\cite{xu2025faildetect} detects failures
of imitation policies without failure data by treating detection as
sequential out-of-distribution detection, and SAFE~\cite{gu2025safe}
detects failures of VLA policies across tasks.
These monitors predict whether an episode or a policy will fail.
Action-risk halting predicts a narrower quantity, namely whether a single
forecast would change the action of a frozen policy, and it makes this
prediction before the policy acts, for every candidate horizon.
It borrows temperature scaling and the threshold rule of selective
classification, and it reports empirical calibration on held-out episodes
rather than a distribution-free guarantee.

\subsection{Uneven Use of Visual Tokens by VLA Policies}
\label{sec:related:tokens}

Variance that weights every token equally matters only if the policy does
not.
Work on efficient inference suggests that it does not.
FastV~\cite{chen2024fastv} prunes visual tokens of large vision-language
models after the early layers by their attention, and
Token Merging~\cite{bolya2023tome} merges similar tokens in Vision
Transformers, VLA-Cache~\cite{xu2025vlacache} and
EfficientVLA~\cite{yang2025efficientvla} reuse or remove visual tokens in
VLA policies without retraining, and DeeR-VLA~\cite{yue2024deer} exits a
VLA early when the input does not need the full model.
Attribution methods such as Grad-CAM~\cite{selvaraju2017gradcam},
integrated gradients~\cite{sundararajan2017ig}, and attention
flow~\cite{abnar2020attention} trace a network's decision back to the input
regions or tokens that drive it.
For VLA adaptation, \citet{syed2026notalllayers} diagnose which layers an
adaptation needs to change rather than assuming that all layers matter
equally, and THING~\cite{syed2026thing} drives a frozen vision-based policy
through its visual-token interface by active touch.
These works study which tokens or layers a policy relies on in order to
save compute, explain decisions, or steer the policy.
Action-risk halting uses the same observation for a different purpose.
It does not compute the policy's sensitivity to each token explicitly, but
it learns from labeled forecasts which forecast statistics predict a
change in the action.

\section{Problem Statement}
\label{sec:problem}

A robot executes a manipulation task from a language instruction $g$ over
decision steps $t = 1, \dots, T$.
At step $t$ it receives a camera image $o_t$ and its proprioceptive state
$q_t$.
A frozen visual encoder $\phi$ maps the image to a grid of $N$ patch tokens
of width $d$,
\begin{equation}
  V_t = \phi(o_t) \in \mathbb{R}^{N \times d},
  \label{eq:tokens}
\end{equation}
and a frozen action decoder $P$ maps a token grid, the instruction, and the
proprioceptive state to an action chunk of $H$ actions,
\begin{equation}
  a_t = \bigl(a_{t,0}, \dots, a_{t,H-1}\bigr) = P(V_t, g, q_t;\, \epsilon),
  \label{eq:policy}
\end{equation}
where $\epsilon$ denotes the decoding randomness of $P$.
Each action $a_{t,h}$ consists of a translation, a rotation, and a gripper
command.
The policy is the composition of $\phi$ and $P$, and neither changes in
this paper.

\paragraph{Inputs.}
Besides $o_t$, $g$, and $q_t$, the robot has a frozen forecast model $F$
that predicts future token grids.
At step $t$, $F$ takes the token grids up to $V_t$ and motion descriptors
$m_t$ computed from recent images, and for each horizon
$k \in \{1, \dots, K\}$ it returns $S$ sampled forecasts
$\hat{Z}_t^{(k,1)}, \dots, \hat{Z}_t^{(k,S)}$ and a forecast grid
$X_t(k) \in \mathbb{R}^{N \times d}$ that the policy can consume in place
of $V_t$.
The information available at inference is
\begin{equation}
  \mathcal{I}_t = \Bigl(o_{1:t},\, V_{1:t},\, g,\, q_t,\, m_t,\,
  \bigl\{\hat{Z}_t^{(k,s)}\bigr\}_{k \le K,\, s \le S},\,
  \bigl\{X_t(k)\bigr\}_{k \le K}\Bigr).
  \label{eq:info}
\end{equation}
$\mathcal{I}_t$ excludes the future grids $V_{t+k}$, the simulator state,
and the outcome of the episode.

\paragraph{Action error of a forecast.}
A forecast matters to the robot only through the action that the policy
takes on it.
For horizon $k$, the forecast action and the reference action are
\begin{equation}
  \hat{a}_t(k) = P\bigl(X_t(k), g, q_t;\, \epsilon\bigr),
  \qquad
  a^{*}_t(k) = P\bigl(V_{t+k}, g, q_t;\, \epsilon\bigr),
  \label{eq:actions}
\end{equation}
with the same $q_t$ and $\epsilon$ in both, so that the two actions differ
only through the visual input.
The reference action $a^{*}_t(k)$ is the counterfactual output of the
frozen policy on the true future grid, not an expert action and not the
action that the robot executes at step $t+k$.
The action error of the forecast at horizon $k$ is
\begin{equation}
  E_t(k) = \frac{1}{H} \sum_{h=0}^{H-1}
  \Bigl\| \bigl(\hat{a}_{t,h}(k) - a^{*}_{t,h}(k)\bigr) \oslash \sigma
  \Bigr\|_2^2,
  \label{eq:error}
\end{equation}
where the sum runs over the translation and rotation components,
$\sigma$ holds a fixed scale for each component, and $\oslash$ denotes
element-wise division.
For a tolerance $\delta > 0$, the forecast at horizon $k$ is bad if its
action error exceeds $\delta$ or if any of its $H$ gripper commands differs
from the reference,
\begin{equation}
  b_t(k) = \mathbf{1}\Bigl[\, E_t(k) > \delta \;\lor\;
  \exists\, h : \hat{a}^{\mathrm{grip}}_{t,h}(k) \neq
  a^{*,\mathrm{grip}}_{t,h}(k) \Bigr],
  \label{eq:bad}
\end{equation}
where $\mathbf{1}[\cdot]$ equals one when its argument holds and zero
otherwise.
Because $b_t(k)$ depends on $V_{t+k}$, it is available offline but not at
inference.

\paragraph{Outputs.}
At each step $t$, a decision rule $\rho$ maps $\mathcal{I}_t$ to a
horizon $k_t = \rho(\mathcal{I}_t) \in \{0, 1, \dots, K\}$ within a
per-step deadline $\Delta$.
The policy then acts on the grid
\begin{equation}
  U_t =
  \begin{cases}
    V_t,    & k_t = 0, \\
    X_t(k_t), & k_t \ge 1,
  \end{cases}
  \qquad
  a_t = P(U_t, g, q_t;\, \epsilon),
  \label{eq:output}
\end{equation}
so $k_t = 0$ means that the policy acts on the current observation.

\paragraph{Objective.}
The objective is a decision rule $\rho$ that maximizes the expected task
success of the frozen policy,
\begin{equation}
  \rho^{\star} \in \arg\max_{\rho}\;
  \mathbb{E}\bigl[\, Y \mid \rho \,\bigr],
  \label{eq:objective}
\end{equation}
where $Y \in \{0, 1\}$ indicates whether an episode succeeds and the
expectation runs over initial states, object motions, and instructions of
the task distribution, with $\phi$, $P$, $F$, $K$, and $\Delta$ held fixed.
Because $Y$ depends on all decisions in an episode, the objective also has
a per-decision counterpart.
The coverage of $\rho$ is the fraction of steps at which it uses a
forecast, and its selective risk is the fraction of bad forecasts among
the forecasts it uses,
\begin{equation}
  C(\rho) = \Pr\bigl[k_t \ge 1\bigr],
  \qquad
  R(\rho) = \Pr\bigl[\, b_t(k_t) = 1 \mid k_t \ge 1 \,\bigr].
  \label{eq:coverage}
\end{equation}
For a risk level $\alpha \in (0, 1)$, a good decision rule attains high
$C(\rho)$ with $R(\rho) \le \alpha$.

\section{Method}
\label{sec:method}

\begin{figure}[t]
  \centering
  \includegraphics[width=\linewidth]{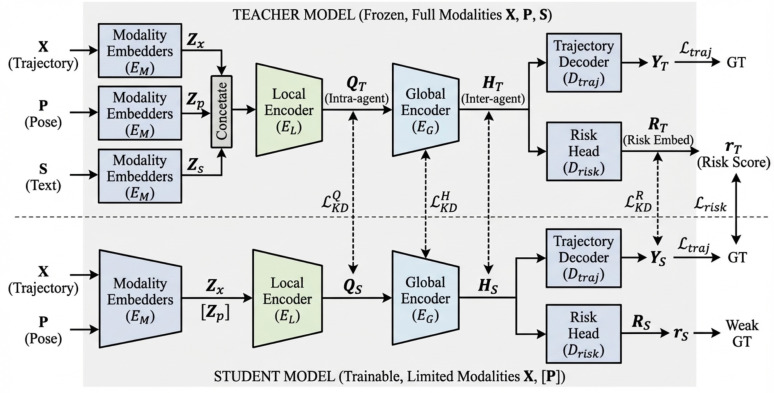}
  \caption{Overview of action-risk halting. The frozen forecast model
  $F$ rolls forward from the current token grid $V_t$. After each horizon
  $k$, the risk head $f_\theta$ maps features $z_t(k)$ of the forecast to a
  calibrated risk $p_t(k)$, and the horizon selector continues while
  $p_t(k) \le \tau$. The frozen policy acts on the forecast at the
  selected horizon $k_t$, or on $V_t$ if the selector accepts no horizon.
  Dashed components run offline.}
  \label{fig:overview}
\end{figure}

Action-risk halting decides at every decision step how far ahead the
frozen policy should look, by judging each forecast according to the
change it would cause in the policy's action.
Before the policy acts, the forecast model rolls forward one horizon at a
time, a risk head estimates the probability that the newest forecast is
bad in the sense of~\eqref{eq:bad}, and a horizon selector stops the
rollout at the first forecast whose risk exceeds a threshold
(Figure~\ref{fig:overview}).
Offline, we label forecasts in simulation, train the risk head on these
labels, and calibrate its output so that the threshold bounds the
selective risk $R(\rho)$.
The encoder $\phi$, the action decoder $P$, and the forecast model $F$ stay
frozen throughout, so action-risk halting changes only the decision rule
$\rho$.

\subsection{Labeling Forecasts Offline}
\label{sec:method:labels}

To learn which forecasts change the action, the risk head needs examples
of good and bad forecasts.
In simulation, the future grid $V_{t+k}$ exists after the episode ends, so
we compute the forecast action $\hat{a}_t(k)$, the reference action
$a^{*}_t(k)$, the action error $E_t(k)$, and the label $b_t(k)$ of
\eqref{eq:actions}--\eqref{eq:bad} for sampled decision steps of recorded
trajectories.
Each labeled forecast is a tuple $(\mathcal{I}_t, k, E_t(k), b_t(k))$ in a
set $\mathcal{D}_{\mathrm{lab}}$.
To avoid biasing the labels toward forecasts that look hard, we sample
decision steps without looking at their action error.
To avoid recomputing the policy on the same inputs, we cache both actions
by trajectory, decision step, horizon, and a hash of the policy weights.
The labels require two forward passes of $P$ per horizon, and they never
enter the robot's computation at inference.
In the experiments, we draw 20 decision steps from each of
1,200 trajectories and label five horizons per
step.

\subsection{Risk Features}
\label{sec:method:features}

The risk head may use only information in $\mathcal{I}_t$, so we summarize
each forecast with statistics that $F$ already produces or that cost one
pass over the token grid.
Let $M_t \subseteq \{1, \dots, N\}$ be the set of tokens that the saliency
mask of $F$ selects at step $t$, and let $v_{t,i}(k)$ be the variance of
token $i$ across the $S$ samples $\hat{Z}_t^{(k,1)}, \dots,
\hat{Z}_t^{(k,S)}$, averaged over its $d$ channels.
The variance rule of AHEAD thresholds the mean
\begin{equation}
  \bar{v}_t(k) = \frac{1}{|M_t|} \sum_{i \in M_t} v_{t,i}(k).
  \label{eq:meanvar}
\end{equation}
To let the risk head weigh tokens unequally, we keep $\bar{v}_t(k)$ and
add the 0.5, 0.9, and 1.0
quantiles of $\{v_{t,i}(k)\}_{i \in M_t}$.
To capture how far the forecast departs from the present, we add the mean
displacement $\frac{1}{|M_t|} \sum_{i \in M_t} \| X_{t,i}(k) - V_{t,i}
\|_2$, where $X_{t,i}(k)$ and $V_{t,i}$ denote row $i$ of the two grids.
To capture how hard the motion is to extrapolate, we add the mean speed
and mean acceleration of the selected tokens from $m_t$, the fraction
$|M_t| / N$ of selected tokens, and the horizon $k$.
To capture what the instruction asks the robot to attend to, we add the
mean and maximum saliency score over $M_t$.
Scalar statistics cannot tell which part of the scene a forecast changes,
so we also add a 32-dimensional projection of the mean-pooled
forecast grid and of its difference from the mean-pooled current grid,
and we fit the projection by principal component analysis on training
grids.
The concatenation of these statistics forms the risk features $z_t(k)$,
which we standardize with the mean $\mu_z$ and standard deviation $s_z$ of
the training split only.

\subsection{Risk Head}
\label{sec:method:head}

To keep the added computation small next to the forecast model, the risk
head $f_\theta$ is a two-layer perceptron with 128 and
64 hidden units and Gaussian error linear unit activations.
It maps $z_t(k)$ to a logit $\ell_t(k)$ for the label $b_t(k)$ and to an
auxiliary output $\hat{y}_t(k)$ for the log action error
$\log(1 + E_t(k))$.
The binary label discards how far the error lies from the tolerance
$\delta$, so we keep this information through the auxiliary output.
We train $f_\theta$ on $\mathcal{D}_{\mathrm{lab}}$ by minimizing
\begin{equation}
  \mathcal{L}(\theta) =
  \mathrm{BCE}\bigl(\ell_t(k),\, b_t(k)\bigr)
  + \lambda_{\mathrm{aux}}\,
  \mathrm{Huber}\bigl(\hat{y}_t(k),\, \log(1 + E_t(k))\bigr),
  \label{eq:headloss}
\end{equation}
averaged over the labeled forecasts, where $\mathrm{BCE}$ denotes the
binary cross-entropy on the logit and $\lambda_{\mathrm{aux}} =
0.5$.
The auxiliary output serves only as a training target, and the decision
rule uses only $\ell_t(k)$.
We train with AdamW at a learning rate of $10^{-3}$ for 50
epochs and select the checkpoint with the lowest validation loss on the
development split.

\subsection{Calibration and Threshold}
\label{sec:method:calibration}

A threshold on the risk bounds the selective risk only if the predicted
probabilities match the observed rate of bad forecasts.
To calibrate the logit, we fit a single temperature $T_c > 0$ by
minimizing the negative log-likelihood of $b_t(k)$ on a calibration set
$\mathcal{D}_{\mathrm{cal}}$ of episodes disjoint from the training and
development episodes~\cite{guo2017calibration}, which gives the calibrated
risk
\begin{equation}
  p_t(k) = \mathrm{sigmoid}\bigl(\ell_t(k) / T_c\bigr).
  \label{eq:risk}
\end{equation}
To bound the selective risk, we then choose the threshold
\begin{equation}
  \tau = \max \Bigl\{ \tau' :
  \hat{R}_{\mathrm{cal}}(\tau') \le \alpha \Bigr\},
  \label{eq:threshold}
\end{equation}
where $\hat{R}_{\mathrm{cal}}(\tau')$ is the fraction of bad forecasts
among the forecasts in $\mathcal{D}_{\mathrm{cal}}$ with $p_t(k) \le
\tau'$.
The largest admissible threshold accepts the most forecasts, so
\eqref{eq:threshold} maximizes the empirical coverage subject to the risk
level, in the manner of selective classification~\cite{geifman2017selective}.
The bound holds empirically on $\mathcal{D}_{\mathrm{cal}}$ and carries no
distribution-free guarantee for new episodes.
In the experiments, we set $\alpha = 0.10$.

\subsection{Horizon Selection}
\label{sec:method:selector}

A forecast helps only if it reaches far enough ahead to cover the time
between image capture and action execution, and it hurts if the policy
acts on a bad one.
To measure how far ahead the policy needs to look, we record the latency
$L_t$ from the timestamp of $o_t$ to the first execution of $a_t$ and
convert it to the lead time $\kappa_t = \lceil L_t / \eta \rceil$ in
control steps of period $\eta$.
The horizon selector (Algorithm~\ref{alg:method}) then rolls $F$ forward
from $k = 1$, computes $p_t(k)$ after each rollout step, and records the
last accepted horizon $\hat{k}_t$.
It stops at the first horizon with $p_t(k) > \tau$, at $K$, or when the
remaining time before the deadline $\Delta$ no longer covers one more
rollout step and the final decoding.
Among the accepted horizons $1, \dots, \hat{k}_t$, it selects the one
closest to the lead time,
\begin{equation}
  k_t =
  \begin{cases}
    \min(\hat{k}_t, \kappa_t), & \hat{k}_t \ge 1, \\
    0, & \text{otherwise},
  \end{cases}
  \label{eq:select}
\end{equation}
so the policy acts on the current grid $V_t$ when the selector accepts no
horizon.
Stopping at the first rejection saves rollout steps, although the risk
need not grow monotonically with the horizon, and the experiments compare
this rule with a scan of all horizons under the same compute budget.
The risk head adds one small perceptron evaluation per horizon and no
forward pass of $P$ beyond the one that decodes $a_t$.

\begin{algorithm}[t]
  \caption{Action-risk halting at decision step $t$}
  \label{alg:method}
  \begin{algorithmic}[1]
    \Require $\mathcal{I}_t$ so far, frozen $F$ and $P$, risk head
             $f_\theta$, temperature $T_c$, threshold $\tau$, lead time
             $\kappa_t$, deadline $\Delta$
    \State $\hat{k}_t \gets 0$
    \For{$k = 1, \dots, K$}
      \If{the time left before $\Delta$ does not cover one rollout step
          and decoding}
        \State \textbf{break}
      \EndIf
      \State Roll $F$ forward to obtain $\hat{Z}_t^{(k,1:S)}$ and $X_t(k)$
      \State Compute $z_t(k)$ and standardize it with $\mu_z$ and $s_z$
      \State $p_t(k) \gets \mathrm{sigmoid}\bigl(\ell_t(k) / T_c\bigr)$
             with $\ell_t(k)$ from $f_\theta(z_t(k))$
      \If{$p_t(k) > \tau$}
        \State \textbf{break}
      \EndIf
      \State $\hat{k}_t \gets k$
    \EndFor
    \State Set $k_t$ by \eqref{eq:select} and $U_t$ by \eqref{eq:output}
    \State \Return $a_t = P(U_t, g, q_t;\, \epsilon)$
  \end{algorithmic}
\end{algorithm}

\section{Experiments}
\label{sec:experiments}

We evaluate action-risk halting in simulation only, on 12
dynamic manipulation settings from four task families and
three stress settings, against seven baselines
and two diagnostic oracles, with ablations and negative controls.
The evaluation has two parts.
An offline part measures how well each acceptance signal ranks and
calibrates the action error of held-out forecasts, and a closed-loop part
measures task success when each signal decides which forecast the policy
receives.
This section describes the setup and reports the results.

\subsection{Setup}
\label{sec:experiments:setup}

\paragraph{Simulator and tasks.}
We use the dynamic simulation scenarios of AHEAD~\cite{syed2026ahead} with
fixed cameras and rigid objects.
The 12 core settings cross four task families
with three motion levels each.
In conveyor pickup, the robot grasps an object on a conveyor at one of
three speeds, with a held-out direction and object instance.
In moving-receptacle placement, the robot places an object into a
receptacle that moves at one of three speeds.
In rolling-object pickup, the robot grasps a ball that starts at one of
three initial velocities, with varied friction and radius.
In accelerating-target pickup, the target accelerates at one of three
levels, with a held-out sign change.
The three stress settings add an abrupt stop, a reversal,
and a contact-induced change of motion, and we report them separately.
To check that the horizon selector does not harm the policy where
forecasting cannot help, we also evaluate static scenes, the counterparts
of the four families with a stationary object.
We include a setting only if the policy succeeds on its static counterpart
in at least 70\% of 50 pilot episodes, so that
failures in the dynamic setting reflect motion rather than an incompetent
policy.
The language instruction of each episode comes from the task definition of
its setting.

\paragraph{Policy and forecast model.}
The policy is the OpenVLA checkpoint~\cite{kim2024openvla} that AHEAD
uses, with the same encoder tap and normalization, and the forecast model
$F$ is the released AHEAD model with its saliency mask, motion
conditioning, and feature alignment layer.
$F$ computes the motion descriptors $m_t$ from optical flow on recent
images, as in AHEAD.
We use $S = 5$ samples and a horizon cap of
$K = 5$, and we freeze the hashes of both checkpoints and of
the code before labeling.

\paragraph{Data and labels.}
We record 1,200 trajectories with the policy acting on the
current observation, balanced across constant-velocity, accelerating,
rolling, and abrupt-change motion.
To prevent leakage between splits, we split by object instance, scene
template, and parent trajectory into 600 training,
200 development, 200 calibration, and
200 test trajectories, and no test trajectory contributes to
normalization, thresholds, hyperparameters, or early stopping.
Labeling 20 decision steps per trajectory at
five horizons yields about 120,000 labeled
forecasts, of which 24\% are bad.
The action scales $\sigma$ are the fixed action-normalization statistics of
the policy's source data, and we set the tolerance $\delta =
0.05$ from the controller tolerance and from a study on the
development split of how much action perturbation changes task success.
The latency $L_t$ comes from the timestamps of image capture, inference
completion, controller dispatch, and first execution that we log in every
episode.

\paragraph{Closed-loop protocol.}
For each core setting, we run 100 initial seeds, and every
method sees the same initial state for a given seed.
Where the simulator prescribes the object motion, as on the conveyor and
the moving receptacle, every method also sees the same motion schedule,
and where contact drives the motion, as for rolling objects, outcomes may
diverge after the first contact.
This yields 1,200 paired episodes per method.
Each stress setting receives 50 paired seeds, and each
static scene receives 100.
We train the risk head with three seeds and report results
pooled over them.
The simulator advances synchronously with inference, and every method
uses the same controller rate and per-step deadline $\Delta =
300$~ms.

\subsection{Baselines, Oracles, and Ablations}
\label{sec:experiments:baselines}

The seven baselines isolate the acceptance rule, so all of
them use the same $\phi$, $P$, $F$, $K$, and $\Delta$.
\begin{itemize}
  \item \textbf{B0 (current observation)} runs the policy on $V_t$ at
        every step.
  \item \textbf{B1 (AHEAD)} uses the published implementation and stopping
        rule of AHEAD.
  \item \textbf{B2 (matched variance halting)} thresholds $\bar{v}_t(k)$
        at the published AHEAD threshold inside the horizon selector of
        Sec.~\ref{sec:method:selector}, so it differs from action-risk
        halting only in its acceptance signal.
  \item \textbf{B3 (fixed horizon)} always forecasts to the single horizon
        with the highest success on the development split.
  \item \textbf{B4 (calibrated variance)} maps $\bar{v}_t(k)$ to a risk by
        logistic regression on $\mathcal{D}_{\mathrm{cal}}$ and sets its
        threshold by~\eqref{eq:threshold}.
  \item \textbf{B5 (motion-and-horizon head)} trains a risk head of the
        same size on the motion features and the horizon alone.
  \item \textbf{B6 (sampled action disagreement)} decodes an action from
        each of the $S$ samples and uses the spread of these actions as
        the risk, calibrated and thresholded as in
        Sec.~\ref{sec:method:calibration}.
        It needs $S$ extra passes of $P$ per horizon, and we charge their
        latency against $\Delta$ in closed loop.
\end{itemize}
Two oracles bound what better forecasts could achieve and are not
deployable.
The full-future oracle O1 gives the policy the true grid
$V_{t+\kappa_t}$, and the masked-future oracle O2 inserts the true future
tokens only at the positions in $M_t$ and keeps the current background,
so the gap between them measures the cost of stale background and
splicing.
The ablations remove one feature group at a time, replace the risk head
with linear logistic regression, skip calibration, vary $S$ and $K$,
replace first-rejection stopping with a scan of all horizons, and remove
the fallback to $V_t$.
The negative controls shuffle the labels within each horizon during
training, add motion only in the background, and move the target while
keeping the rest of the scene fixed.

\subsection{Metrics and Statistics}
\label{sec:experiments:metrics}

Offline, we report Spearman correlation with $E_t(k)$, AUROC and area
under the precision-recall curve (AUPRC) for $b_t(k)$, Brier score,
expected calibration error (ECE) with 15 fixed bins, the area
under the risk-coverage curve (AURC), and the selective risk at matched
coverage.
In closed loop, the primary metric is macro success over the core
settings, and the secondary metrics are time to completion, missed grasps,
deadline misses, fallback fraction, selected horizon, latency at the
median and the 95th percentile, and GPU memory.
For each closed-loop result, we report the mean and the standard error of
the mean (SEM) over initial seeds, where the value of a seed is its success
averaged over the settings in question and, for methods with a trained
risk head, over the three training seeds of the head.
For offline metrics of trained signals, we report the mean and SEM over
the three training seeds of the risk head, and signals
without trained parameters have no seed variation.
For confidence intervals of paired differences, we use a hierarchical
bootstrap that resamples settings and then paired seeds within each
setting, and we never treat frames or risk-head seeds as independent
episodes.
We adjust the confirmatory secondary comparisons with the Holm method and
report ablations as paired differences with their SEM over seeds.
Labeling costs about 10 GPU-hours, training one risk head
takes under 10 minutes on one GPU, and the closed-loop
evaluation takes about 240 simulator-hours on
NVIDIA A100 GPUs.

\subsection{Latent variance ranks action error weakly}
\label{sec:experiments:ranking}

\begin{table}[t]
  \centering
  \caption{Offline ranking and calibration of acceptance signals on the
  test split. Higher is better for Spearman, AUROC, and AUPRC, and lower is
  better for Brier, ECE, and AURC. Trained signals show the mean and SEM over
  three training seeds of the risk head. Calibrating a single
  score does not change its ranking, so B2 and B4 share their ranking
  metrics. B6 needs $S$ extra passes of the policy per horizon.}
  \label{tab:offline}
  \footnotesize
  \setlength{\tabcolsep}{4pt}
  \begin{tabular}{@{}lcccccc@{}}
    \toprule
    Signal & Spearman & AUROC & AUPRC & Brier & ECE & AURC \\
    \midrule
    Latent variance (B2, B4)
      & 0.31 & 0.71 & 0.43
      & 0.162 & 0.024 & 0.118 \\
    Motion and horizon (B5)
      & $0.24_{\pm 0.005}$ & $0.66_{\pm 0.003}$ & $0.36_{\pm 0.004}$
      & $0.171_{\pm 0.001}$ & $0.027_{\pm 0.002}$ & $0.131_{\pm 0.001}$ \\
    Sampled action disagreement (B6)
      & 0.52 & 0.80 & 0.57
      & 0.140 & 0.031 & 0.093 \\
    Action-risk halting
      & $0.49_{\pm 0.008}$ & $0.79_{\pm 0.002}$ & $0.55_{\pm 0.006}$
      & $0.137_{\pm 0.001}$ & $0.019_{\pm 0.002}$ & $0.094_{\pm 0.001}$ \\
    \bottomrule
  \end{tabular}
\end{table}

Table~\ref{tab:offline} reports the offline metrics.
Latent variance correlates with the action error at Spearman
0.31, and the correlation falls from 0.44
under constant velocity to 0.15 under abrupt motion change
and from 0.38 at $k = 1$ to 0.19 at $k = 5$.
The risk head raises the AUROC from 0.71 to
$0.79 \pm 0.002$ (mean $\pm$ SEM over training seeds of the
head), a gain of 0.08 with a paired 95\%
confidence interval of [0.06, 0.10] that excludes zero.
Because B4 and action-risk halting share the calibration step and differ
in their features, the gain comes from the features rather than from
calibration.
Sampled action disagreement attains an AUROC 0.01 higher
than the risk head, within the confidence interval of the difference,
at the cost of $S$ extra passes of the policy per horizon.
The masked-future oracle O2 yields a bad-forecast rate of
7\% against 24\% for $F$, so stale background
and splicing account for about 30\% of the bad forecasts,
and the forecast of the selected tokens accounts for the rest.

\subsection{Action-risk halting accepts fewer bad forecasts at matched coverage}
\label{sec:experiments:selective}

At the coverage of matched variance halting on the test split,
$C(\rho) = 0.62$, the selective risk falls from
0.16 with B2 to $0.11 \pm 0.002$ with
action-risk halting,
a relative reduction of 31\% with a 95\% confidence interval
of [22, 39]\%.
At the risk level $\alpha = 0.10$ that sets $\tau$, the
realized selective risk on the test split is 0.104 at a
coverage of 0.57, whereas calibrated variance at the same
$\alpha$ reaches a coverage of only 0.41.

\subsection{Action-risk halting raises macro success by \texorpdfstring{6.8}{6.8} points over matched variance halting}
\label{sec:experiments:closedloop}

\begin{table}[t]
  \centering
  \caption{Closed-loop success (\%) per task family, macro success over
  the 12 core settings, and success over the
  three stress settings. Each family value averages three
  settings with 100 paired seeds each, and each stress value
  averages three settings with 50 paired seeds each. Values
  are mean and SEM over initial seeds. The oracles are not deployable.}
  \label{tab:closedloop}
  \footnotesize
  \setlength{\tabcolsep}{4pt}
  \begin{tabular}{@{}lcccccc@{}}
    \toprule
    Method & Conveyor & Receptacle & Rolling & Accelerating
      & Macro & Stress \\
    \midrule
    B0 Current observation
      & $38.0_{\pm 2.8}$ & $52.3_{\pm 2.6}$ & $33.7_{\pm 2.8}$
      & $40.8_{\pm 3.0}$ & $41.2_{\pm 1.3}$ & $18.7_{\pm 3.2}$ \\
    B1 AHEAD
      & $54.7_{\pm 2.9}$ & $63.0_{\pm 2.5}$ & $49.3_{\pm 2.9}$
      & $53.0_{\pm 2.7}$ & $55.0_{\pm 1.3}$ & $26.0_{\pm 3.1}$ \\
    B2 Matched variance halting
      & $56.0_{\pm 2.5}$ & $64.3_{\pm 2.6}$ & $50.7_{\pm 2.8}$
      & $54.2_{\pm 2.8}$ & $56.3_{\pm 1.4}$ & $27.3_{\pm 3.6}$ \\
    B3 Fixed horizon
      & $53.3_{\pm 2.5}$ & $61.0_{\pm 2.8}$ & $45.7_{\pm 2.9}$
      & $48.4_{\pm 3.0}$ & $52.1_{\pm 1.3}$ & $22.0_{\pm 3.5}$ \\
    B4 Calibrated variance
      & $57.3_{\pm 2.7}$ & $65.7_{\pm 2.5}$ & $52.7_{\pm 2.7}$
      & $56.3_{\pm 2.9}$ & $58.0_{\pm 1.4}$ & $29.3_{\pm 2.9}$ \\
    B5 Motion-and-horizon head
      & $54.3_{\pm 2.3}$ & $62.0_{\pm 2.0}$ & $48.0_{\pm 2.2}$
      & $49.3_{\pm 2.2}$ & $53.4_{\pm 1.1}$ & $24.7_{\pm 2.5}$ \\
    B6 Sampled action disagreement
      & $59.0_{\pm 2.9}$ & $65.0_{\pm 2.3}$ & $53.3_{\pm 3.0}$
      & $51.1_{\pm 2.9}$ & $57.1_{\pm 1.4}$ & $28.7_{\pm 3.4}$ \\
    Action-risk halting
      & $61.7_{\pm 2.1}$ & $68.3_{\pm 2.0}$ & $58.3_{\pm 2.0}$
      & $64.1_{\pm 2.0}$ & $63.1_{\pm 1.0}$ & $32.0_{\pm 2.2}$ \\
    \midrule
    O1 Full-future oracle
      & $70.3_{\pm 2.8}$ & $76.0_{\pm 2.3}$ & $68.7_{\pm 2.4}$
      & $70.6_{\pm 2.4}$ & $71.4_{\pm 1.3}$ & $41.3_{\pm 3.8}$ \\
    O2 Masked-future oracle
      & $67.0_{\pm 2.4}$ & $73.7_{\pm 2.4}$ & $64.3_{\pm 3.0}$
      & $67.8_{\pm 2.5}$ & $68.2_{\pm 1.3}$ & $38.0_{\pm 3.9}$ \\
    \bottomrule
  \end{tabular}
\end{table}

Table~\ref{tab:closedloop} reports closed-loop success.
Action-risk halting raises macro success from $56.3 \pm 1.4$\%
with matched variance halting to $63.1 \pm 1.0$\% (mean
$\pm$ SEM over seeds), a gain of
6.8 percentage points with a paired 95\% confidence interval
of [3.2, 10.4] that excludes zero.
The gain is largest for accelerating targets
($9.9 \pm 2.4$ points) and rolling objects
($7.6 \pm 2.6$ points, mean $\pm$ SEM of the paired
difference over seeds), the families in which
latent variance ranks action error worst.
Over calibrated variance, the gain is 5.1 points
([1.6, 8.7]), which separates the effect of the features
from that of calibration in closed loop.
Sampled action disagreement ranks forecasts about as well as the risk
head offline, but its extra policy passes push 9.8\% of its
steps past the deadline, and its macro success of $57.1 \pm 1.4$\% lies
6.0 points below that of action-risk halting.
On the stress settings, action-risk halting reaches
$32.0 \pm 2.2$\% against $27.3 \pm 3.6$\% for
matched variance halting, a numerically higher success whose paired
difference lies within two SEM, and all methods remain far below the full-future
oracle.
Action-risk halting closes 45\% of the gap between matched
variance halting and O1, so better forecasts, rather than better
acceptance, would be needed for most of the remaining gap.

\subsection{Success on static scenes changes by less than one point}
\label{sec:experiments:static}

\begin{table}[t]
  \centering
  \caption{Success on static scenes, behavior of the horizon selector on
  the core settings, and cost. Static success shows the mean and SEM over
  initial seeds. Latency runs from image capture to the first execution of
  the action. B6 runs online with its extra policy passes.}
  \label{tab:static}
  \footnotesize
  \setlength{\tabcolsep}{4pt}
  \begin{tabular}{@{}lcccccc@{}}
    \toprule
    Method & Static (\%) & Fallback & Mean $k_t$ & p50/p95 (ms)
      & Missed $\Delta$ (\%) & GPU (GB) \\
    \midrule
    B0 Current observation
      & $78.4_{\pm 2.0}$ & n/a & $0$ & 196/214
      & 0.0 & 15.2 \\
    B2 Matched variance halting
      & $77.1_{\pm 2.3}$ & 0.21 & 3.4
      & 241/268 & 1.2 & 16.1 \\
    B6 Sampled action disagreement
      & $76.2_{\pm 2.1}$ & 0.26 & 2.8
      & 412/455 & 9.8 & 17.9 \\
    Action-risk halting
      & $77.8_{\pm 1.5}$ & 0.29 & 2.9
      & 244/272 & 1.3 & 16.1 \\
    \bottomrule
  \end{tabular}
\end{table}

Table~\ref{tab:static} reports success on static scenes and the cost of
each acceptance rule.
On static scenes, action-risk halting reaches $77.8 \pm 1.5$\%
against $78.4 \pm 2.0$\% for the current-observation policy,
a change of $-0.6$ points
with a 95\% confidence interval of [$-2.1$, $0.9$] that
includes zero.
On the core settings, action-risk halting falls back to the current
observation at 29\% of steps against 21\% for
matched variance halting and selects a numerically shorter mean horizon,
2.9 against 3.4 steps.
The risk head has 18,114 parameters and adds
3 ms to the median latency and no measurable GPU memory.

\subsection{Pooled embeddings and variance quantiles carry most of the ranking gain}
\label{sec:experiments:ablations}

\begin{table}[t]
  \centering
  \caption{Ablations. AUROC on the offline test split and change in macro
  success (percentage points) relative to the full method on the core
  settings with 100 paired seeds per setting. AUROC shows the
  mean and SEM over three training seeds of the risk head,
  and $\Delta$ shows the mean and SEM of the paired difference over
  initial seeds.}
  \label{tab:ablations}
  \small
  \begin{tabular}{@{}lcc@{}}
    \toprule
    Variant & AUROC & $\Delta$ macro success \\
    \midrule
    Full action-risk halting & $0.79_{\pm 0.002}$ & $0.0$ \\
    Without pooled embeddings & $0.74_{\pm 0.004}$ & $-3.4_{\pm 0.6}$ \\
    Without variance quantiles & $0.75_{\pm 0.002}$ & $-2.7_{\pm 0.5}$ \\
    Without motion features & $0.76_{\pm 0.004}$ & $-2.1_{\pm 0.5}$ \\
    Without saliency statistics & $0.78_{\pm 0.002}$ & $-0.6_{\pm 0.3}$ \\
    Without auxiliary regression & $0.78_{\pm 0.002}$ & $-0.5_{\pm 0.3}$ \\
    Linear logistic risk model & $0.75_{\pm 0.001}$ & $-2.9_{\pm 0.6}$ \\
    Without calibration & $0.79_{\pm 0.002}$ & $-1.8_{\pm 0.5}$ \\
    $S = 1$ (no variance features) & $0.73_{\pm 0.002}$ & $-3.8_{\pm 0.7}$ \\
    $S = 3$ & $0.78_{\pm 0.003}$ & $-0.7_{\pm 0.3}$ \\
    $K = 10$ & $0.79_{\pm 0.003}$ & $+0.4_{\pm 0.3}$ \\
    Scan of all horizons & $0.79_{\pm 0.002}$ & $+0.3_{\pm 0.3}$ \\
    Without fallback to $V_t$ & $0.79_{\pm 0.002}$ & $-2.4_{\pm 0.5}$ \\
    \bottomrule
  \end{tabular}
\end{table}

Table~\ref{tab:ablations} reports the ablations.
Removing the pooled embeddings or the variance quantiles costs the most
AUROC, 0.05 and 0.04, which is consistent with
the risk head using information about where in the scene the forecast
changes and how unevenly the samples disagree.
Removing either group also lowers macro success, by $3.4 \pm 0.6$
and $2.7 \pm 0.5$ points.
Skipping calibration leaves the ranking unchanged but lowers success by
$1.8 \pm 0.5$ points, because the uncalibrated threshold
accepts more bad forecasts, and removing the fallback lowers success by
$2.4 \pm 0.5$ points.
The saliency statistics and the auxiliary regression change success by
at most two SEM.
Scanning all horizons and raising the cap to $K = 10$ change success by
$+0.3 \pm 0.3$ and $+0.4 \pm 0.3$ points,
within two SEM of zero, so the first-rejection rule loses little in our
experiments.

\subsection{The risk head responds to target motion and not to background motion}
\label{sec:experiments:controls}

With labels shuffled within each horizon, the AUROC of the risk head
falls to 0.61, close to the 0.60 that the
horizon alone attains, so the risk head does not exploit the horizon
prior alone.
When only the background moves, latent variance rises by
38\% and matched variance halting stops at the first horizon
in 44\% of steps, whereas the mean risk changes by
0.01 and action-risk halting keeps its horizon.
When we move the target and keep the rest of the scene fixed, the mean
risk rises by 0.21.
These results suggest that the risk head responds to visual change that
affects the action rather than to visual change in general.
That the risk head reads the location of the change from the pooled
embeddings is an untested candidate explanation.

\section{Conclusion}
\label{sec:conclusion}

This paper asked whether the uncertainty of a latent forecast tells a
frozen VLA policy when to trust the forecast, and proposed action-risk
halting, which accepts a forecast by the predicted change in the policy's
action instead of by latent variance.
In our experiments, latent variance ranked the action error of forecasts
weakly, most of all for accelerating and rolling objects and at longer
horizons, and a small calibrated risk head ranked bad forecasts better and
accepted fewer of them at matched coverage.
In closed loop, replacing only the acceptance rule of AHEAD raised macro
success over matched variance halting at the same forecast model, policy,
horizon cap, and deadline, without a measurable loss on static scenes.
Sampled action disagreement ranked forecasts about as well offline, but
its extra policy passes missed the deadline often enough to lose in closed
loop.
These results suggest that, when a frozen policy acts on predicted
observations, the quantity worth predicting about a forecast is its
effect on the action, and that a learned estimate of this effect can be
cheap enough to use at every control step.

\section{Limitations and Future Work}
\label{sec:limitations}

All experiments run in simulation with fixed cameras, rigid objects, and
known control timing, and the risk head learns from labels that require
the true future observation.
On a real robot, the future image exists only after the fact and carries
sensor noise and delay, so labeling would need logged trajectories and
time alignment, and the transfer of a risk head trained in simulation
remains untested.

The label measures agreement between the policy's action on a forecast and
its action on the true future, not the success of the action.
Where the policy itself errs on the true future, a good forecast inherits
the error, and the oracle results bound what any acceptance rule can
recover.
The tolerance $\delta$ and the action scales $\sigma$ encode a judgment
about which action differences matter, and Sec.~\ref{sec:experiments}
reports results for one tolerance only.

The calibration of the risk head is empirical.
It holds on held-out episodes from the same simulator and task families,
and it carries no distribution-free guarantee under a shift in objects,
motions, or scenes.
Conformal prediction~\cite{angelopoulos2021gentle} could provide a
finite-sample bound on the selective risk under exchangeability, which is
a natural next step.

The risk head depends on the policy, the forecast model, and the encoder
tap, so a new checkpoint of any of them requires new labels and a new
head.
The experiments use one policy, and replication on a second compatible
policy, such as a flow-matching VLA~\cite{black2024pi0}, would test
whether the features generalize across action decoders.

Action-risk halting decides when to trust a forecast but does not make
forecasts better.
The full-future oracle remains well above every deployable method, and
the masked-future oracle attributes part of the gap to stale background
and splicing.
Training the forecast model with an action-consistency term, in the
spirit of decision-aware models~\cite{lambert2020objective,grimm2020value},
could reduce bad forecasts at their source, and the risk head would then
need recalibration for each forecast model.

Finally, the first-rejection rule assumes that a rejected horizon predicts
the rejection of later ones.
In our experiments, scanning all horizons changed success little, but
settings with intermittent occlusion could reward a scan.

Regarding broader impact, a rule that withholds forecasts that would
change a robot's action could make predictive control safer around moving
objects.
The same rule could also create misplaced confidence if users read a
calibrated risk as a guarantee, so deployments should report the
empirical risk level and the conditions under which they measured it.

\bibliographystyle{unsrtnat}
\bibliography{references}

\end{document}